\documentclass{article}
\usepackage[T1]{fontenc}
\usepackage{microtype}
\usepackage{graphicx}
\usepackage{booktabs}
\usepackage{amsmath,amssymb}
\usepackage{placeins}
\usepackage{hyperref}

\usepackage[preprint]{icml2026}
\makeatletter
\renewcommand{\printAffiliationsAndNotice}[1]{\global\icml@noticeprintedtrue}
\makeatother
\icmltitlerunning{AstraForge: Continual Learning Capability Evolution by Efficient Weight Space Programming}

\usepackage{enumitem}

\newif\ifshowrevisions
\showrevisionstrue % Use \showrevisionsfalse to typeset without editorial markup.
\ifshowrevisions
  \newcommand{\jf}[1]{\textcolor{blue}{jifeng:[#1]}}
  \definecolor{AstraRevision}{RGB}{0,105,83}
  
\else
  \newcommand{\jf}[1]{\ifhmode\unskip\fi}
  \colorlet{AstraRevision}{black}
  \hypersetup{allcolors=black}
  
\fi
\DeclareRobustCommand{\jfmark}[1]{%
  \ifshowrevisions
    \mbox{\hypertarget{jf-note-#1}{}%
      \hyperlink{jf-revision-#1}{\textcolor{blue}{\textbf{[JF-#1]}}}}%
    \nobreakspace
  \fi
}
\DeclareRobustCommand{\revmark}[1]{%
  \ifshowrevisions
    \mbox{\hypertarget{jf-revision-#1}{}%
      \hyperlink{jf-note-#1}{\textcolor{AstraRevision}{\textbf{[JF-#1]}}}}%
    \nobreakspace
  \fi
}
\newcommand{\ourmodel}{AstraForge}

\newcommand{\mechanismfigure}{%
\begin{figure*}
\captionsetup{hypcap=false}
\includegraphics[width=\textwidth]{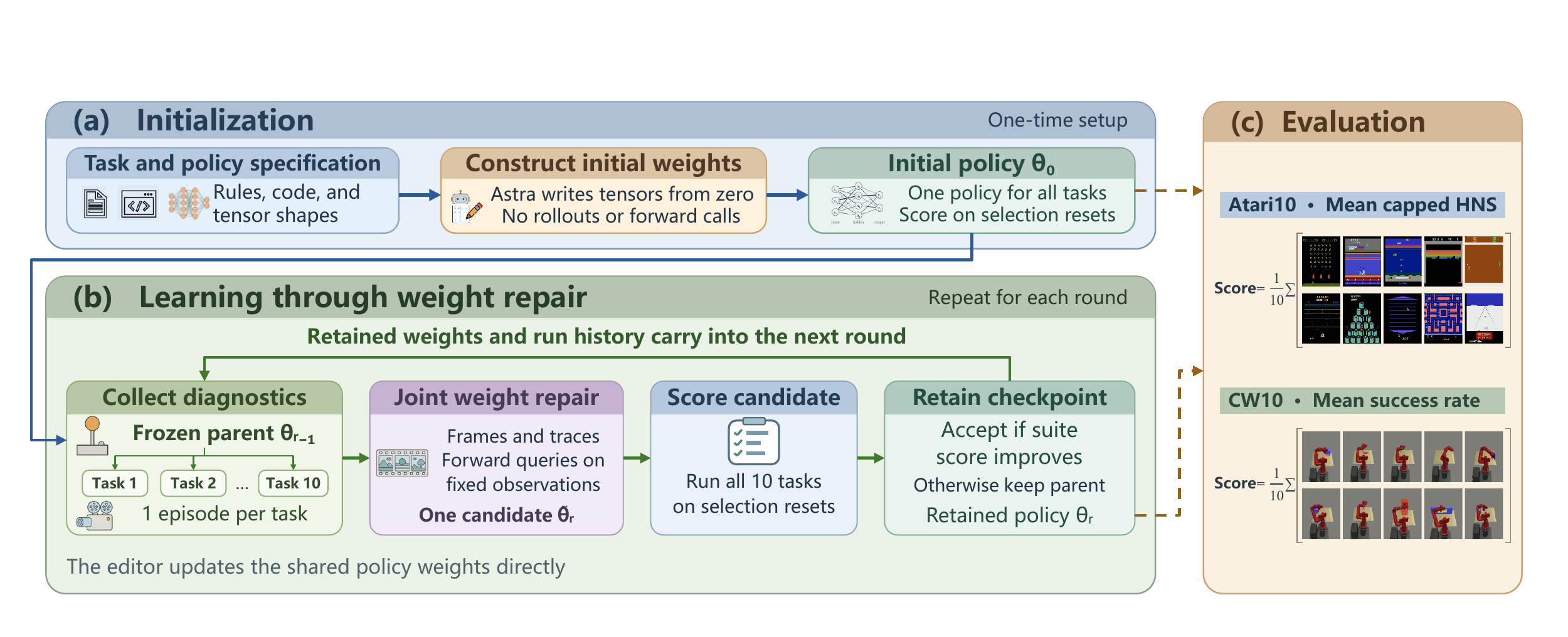}
\captionof{figure}{Overview of \textbf{AstraForge}. \textbf{(a)} In \emph{Specification-Driven Weight Construction}, a language model synthesizes an initial shared policy directly from zero-initialized tensors using task and environment specifications before any rollout. \textbf{(b)} In \emph{Behavior-Guided Iterative Weight Repair}, the controller records rollouts of the retained policy, supplies visual previews, clips, and fixed-observation forward probes to the editor, and commits candidate weight edits under strict suite-level gating on selection resets. \textbf{(c)} Frozen final policies (and initial constructions on Atari10) are evaluated autonomously on independent resets ($N$ denotes episodes per task on CW10).}
\label{fig:astra-v2-overview}
\end{figure*}}

\begin{document}
\raggedbottom

\twocolumn[
\icmltitle{AstraForge: Continual Learning Capability Evolution by \\ Efficient Weight Space Programming}

\icmlsetsymbol{corresponding}{*}
\begin{icmlauthorlist}
  \icmlauthor{Ningning Jiang}{jlu}\unskip,\enspace
  \icmlauthor{Runliang Niu}{jlu}\unskip,\enspace
  \icmlauthor{Jifeng Hu}{jlu,corresponding}\unskip,\enspace
  \icmlauthor{Yi Chang}{jlu,kdhmi}\unskip,\enspace
  \icmlauthor{Hechang Chen}{jlu,kdhmi}\par
  \textsuperscript{1}School of Artificial Intelligence, Jilin University\par
  \textsuperscript{2}Engineering Research Center of Knowledge-Driven Human-Machine Intelligence, Jilin University\par
  {\small
    \href{mailto:jiangnn2225@mails.jlu.edu.cn}{jiangnn2225@mails.jlu.edu.cn},
    \href{mailto:jifenghu@jlu.edu.cn}{jifenghu@jlu.edu.cn},
    \href{mailto:chenhc@jlu.edu.cn}{chenhc@jlu.edu.cn}\par}
  {\footnotesize \textsuperscript{*}Corresponding author.\par}
\end{icmlauthorlist}

\icmlkeywords{Multi-task control, policy synthesis, direct weight editing, language models, Atari, robotic manipulation}

\vskip 0.3in
]

\printAffiliationsAndNotice{}

\begin{abstract}
Weight-space programming enables large language models (LLMs) to write the weights of neural control policies directly from task specifications.
However, one-shot synthesis leaves open how to refine a shared policy from experience, as weight edits that improve one task can impair performance on others.
To address this challenge, we propose \textbf{\ourmodel{}}, a gradient-free framework that combines \emph{Specification-Driven Weight Construction} with \emph{Behavior-Guided Iterative Weight Repair}.
Specifically, the LLM first constructs a compact shared policy from task descriptions and environment code without observing any rollouts.
Then in each repair round, it examines one episode per task and tests how candidate weight edits change the policy's outputs on recorded observations.
We retain an edit only if it raises the mean score across tasks on a fixed set of initial conditions.
Finally, the policy acts without the LLM.
In the experiments, our method raises the mean capped human-normalized score from $12.08\%$ to $54.22\%$ on held-out resets on Atari10.
While the strongest baseline achieves $17.01\%$ with the same settings.
Across ten robotic manipulation tasks in Continual World (CW10), our method achieves $94.13\%$ mean success with a single action head and no task identifiers.
\end{abstract}

\mechanismfigure

\section{Introduction}
\label{sec:intro}

Task specifications and environment source code can encode control-relevant structure before an agent interacts with its environment~\citep{takehi2026sparks}.
For example, the relative positions of the ball and paddle inform interception in Atari games~\citep{anand2019atariari}, and the relative positions of the gripper and target object guide reaching and grasping in robotic manipulation~\citep{yu2020metaworld}.
Large language models (LLMs) have leveraged such priors to synthesize executable control programs~\citep{liang2022code} or design reward functions for reinforcement learning (RL)~\citep{ma2023eureka}. 
More recently, \emph{weight-space programming} has shown that LLMs can bypass code wrappers and gradient-based optimizers altogether, writing the numerical parameters of compact neural policies directly from task descriptions and source code~\citep{takehi2026sparks,gross2026weight}. 
This paradigm makes it possible to instantiate and evaluate a deployable neural policy before collecting a single environment rollout.

However, one-shot weight synthesis~\citep{takehi2026sparks,gross2026weight} leaves open how a single shared neural policy can iteratively learn and evolve from closed-loop experience across a multi-task suite.
While an episode's scalar return summarizes overall success, the underlying trajectory reveals the specific observations and action choices that precede failure. 
Exploiting this behavioral evidence directly in weight space poses two fundamental challenges. 
1) Without gradients or backpropagation, the editor must perform credit assignment from raw trajectories to precise numerical parameter increments that alter behavior on the relevant states. 
% JF-02: references on cross-task interference.
2) Because a compact network shares parameters across tasks, a weight edit that corrects one behavior can inadvertently degrade performance on another~\citep{khetarpal2022towards,wolczyk2021continual}.
Thus, in this paper, we seek to answer the following central question:
\begin{center}
\emph{Can a single neural policy iteratively evolve its capabilities from closed-loop experience when an LLM directly programs and repairs its weights without gradient updates?}
\end{center}

We answer this question in the affirmative through the key insight of decoupling specification-based initialization from gated and behavior-guided sparse weight repair.
Figure~\hyperref[fig:astra-v2-overview]{1} illustrates the overall design of \textbf{\ourmodel{}}, which integrates two complementary stages: \emph{Specification-Driven Weight Construction (SWC)} and \emph{Behavior-Guided Iterative Weight Repair (BWR)}. 
In SWC, an LLM populates zero-initialized tensors directly from the network architecture, observation and action conventions, task descriptions, and environment code excerpts, producing an immediately executable checkpoint with zero rollouts and zero forward queries.
In BWR, the shared policy improves over successive repair rounds. 
Within each round, an external controller rolls out one diagnostic episode per task under the retained parent policy, supplies visual previews, inspectable trajectory clips, and fixed-observation forward probes to the editor, and commits a proposed joint checkpoint only if the policy strictly improves the mean selection score across the task suite.
Throughout the entire process, zero gradient updates are computed, and the final frozen network acts autonomously at deployment without invoking the LLM.

We conduct extensive experiments on Atari tasks (\textbf{Atari10}, anchored on raw Arcade Learning Environment (ALE) RAM as the primary observation interface) and Continual World robotic manipulation tasks (\textbf{CW10})~\citep{wolczyk2021continual}, where every task is accessible at construction and revisited during repair.
We evaluate all frozen checkpoints on independent reset panels and compare against continual and multi-task RL baselines as well as systematic interface, edit-placement, diagnostic, and budget ablations.
On Atari10, \ourmodel{} improves the mean capped human-normalized score (HNS) by $42.13$ percentage points (pp) over the paired initial policies on held-out resets. 
Besides, our method reaches $54.22\%$ mean capped HNS, compared with $17.01\%$ for the strongest of eight PPO baselines using the same raw RAM inputs.
On CW10, the shared-head policy reaches $94.13\%$ mean success on fresh resets, while the highest mean among ten published SAC references is $83\%$ under task-specific heads and stochastic evaluation.

In summary, our main contributions are fourfold:
\begin{itemize}[noitemsep,leftmargin=*]
\setlist{nolistsep} 
  \item We introduce \textbf{\ourmodel{}}, a two-stage framework combining specification-driven weight construction (SWC) and behavior-guided iterative weight repair (BWR) to synthesize and refine a compact, autonomously deployable shared policy without gradient updates.
  \item The repair mechanism can provide effective performance improvement. Every repaired raw RAM policy improves over its own construction on Atari10. On CW10, a single shared head solves most manipulation tasks reliably from spatial coordinates alone.
  \item Structure information in the observation, e.g., in Atari10, named RAM fields and tracked objects, gives the editor a stronger initial policy. Raw RAM gains the most from repair and finishes with the highest suite score.
  \item We find that shuffling the editor's weight increments prevents acceptance in the OCAtari Vision controls. A separate CW10 sweep shows that successful repairs can change very few weights.
\end{itemize}

\section{Related Work}
\label{sec:related}

\paragraph{Language models for control.}
LLMs have been widely applied to decision-making by generating executable policy code that invokes perception and control primitives~\citep{liang2022code} or by iteratively designing reward functions that guide downstream reinforcement learning~\citep{ma2023eureka}. 
Similarly, LLM-driven agentic search frameworks optimize high-level code or workflow structures from evaluation feedback~\citep{hu2024automated,jiang2025aide}. 
In contrast, AstraForge writes numerical parameters directly into the policy network, which eliminates runtime LLM inference and external code wrappers, allows immediate evaluation after zero-rollout construction, and enables fine-grained tracking of behavioral changes at the tensor level.

\paragraph{Direct weight-space programming.}
Recent studies demonstrate that LLMs can read and write neural-network weights directly without gradient optimizers.
\citet{takehi2026sparks} present initial demonstrations of recognizing trained networks, synthesizing small game-playing policies from rules and source code, and repairing a single physical-control policy.
\citet{gross2026weight} extend weight-space programming to small Markov decision processes by coupling an LLM weight editor with formal probabilistic model checking against temporal-logic specifications.
Unlike these single-task or formally verified settings, AstraForge investigates how a single shared neural policy iteratively evolves across a multi-task control suite when the editor relies solely on sampled rollouts, forward probes, and suite-level scores.

\paragraph{Feedback-driven search and weight editing.}
Iterative refinement frameworks prompt LLMs to revise discrete candidates from scalar feedback~\citep{yang2024large,madaan2023self}, while derivative-free policy search methods such as evolution strategies estimate parameter updates from noisy return perturbations~\citep{salimans2017evolution}.
Rather than relying solely on black-box return gradients, AstraForge provides trajectory previews, failure clips, and exact forward-pass queries, enabling the editor to inspect how candidate weight increments reshape action logits on specific states.
In the weight-editing literature, task arithmetic~\citep{ilharco2023editing}, TIES-Merging~\citep{yadav2023ties}, and self-adaptive weight modulation~\citep{sun2025transformer,zweiger2025self} recombine or adapt pretrained checkpoints. 
By contrast, AstraForge realizes the weight initialization directly from zero-initialized tensors using task specifications alone.

\paragraph{Multi-task and continual reinforcement learning.}
Continual RL studies how agents acquire new skills while mitigating catastrophic forgetting and loss of plasticity across sequential tasks~\citep{khetarpal2022towards,wolczyk2021continual,dohare2024loss}. 
Prior methods broadly fall into three families: regularization-based approaches such as EWC~\citep{kirkpatrick2017overcoming}, MAS~\citep{aljundi2018mas}, and VCL~\citep{nguyen2018vcl}; rehearsal and distillation approaches such as DER++~\citep{buzzega2020dark}, A-GEM~\citep{chaudhry2019agem}, and Policy Distillation~\citep{rusu2016policydistillation}; and structure- or modularity-based approaches such as PackNet~\citep{mallya2018packnet}, CompoNet~\citep{malagon2024selfcomp}, and CKA-RL~\citep{Hu2025}. 
We benchmark AstraForge against representative methods from all three families on Atari10 and CW10. 
Because AstraForge has access to all tasks at construction and revisits the full suite during repair, its per-task trajectories directly characterize cross-task interference under joint multi-task access rather than strict sequential arrival.

\section{Preliminaries and Task Preprocessing}
\label{sec:instantiations}

\subsection{Reinforcement Learning and Multi-Task Control}
\label{sec:problem}

We consider a fixed suite of $K$ finite-horizon control tasks $\{T_1, \ldots, T_K\}$ provided to the weight editor prior to any environment interaction. Each task $T_k$ is modeled as a Markov Decision Process (MDP) $\mathcal{M}_k = \langle \mathcal{S}_k, \mathcal{A}_k, \mathcal{T}_k, {r_k}, H, \mu_{0,k} \rangle$, with state space $\mathcal{S}_k$, action space $\mathcal{A}_k$, transition kernel $\mathcal{T}_k$, reward function $r_k$ , horizon $H$, and initial-state distribution $\mu_{0,k}$. An observation wrapper maps each environment state $s_t \in \mathcal{S}_k$ to a unified input vector $o_t$ consumed by a single shared policy $\pi_\theta$ parameterized by $\theta$. At each time step, the policy maps $o_t$ to an action, the environment returns a reward and transitions to the next state, and the episode return is the sum of rewards over the trajectory. The Atari10 observation includes a one-hot game identifier. On CW10, the shared policy uses spatial coordinates to infer the required behavior.

Continual reinforcement learning studies how policies acquire skills over time while retaining previously learned behaviors~\citep{khetarpal2022towards,wolczyk2021continual}. In sequential continual RL, access to earlier tasks can end as new ones arrive. Our fixed-suite setting gives the editor access to every task at construction and revisits them during repair. Parameter sharing can still cause interference when the same update affects several tasks.

\subsection{Atari10 Observation Structure and Policy}
\label{sec:inst-atari}

Our Atari10 benchmark comprises ten Arcade Learning Environment games~\citep{machado2018revisiting}, listed in the training order used by the sequential PPO baselines: Space Invaders, Kung-Fu Master, Seaquest, Breakout, Pong, Beam Rider, Q*bert, Asterix, Ms.\ Pac-Man, and Enduro.

At each decision step, our primary Atari10 policy observes all bytes of ALE console RAM in address order. 
The whole dimensional input vector concatenates a $10$-dimensional one-hot game indicator with ten $128$-byte game blocks: the active game populates its designated block with raw RAM bytes scaled by $1/255$, while all inactive blocks are zero-padded.
Our interface ablations (Section~\hyperref[sec:ablations]{5.5}) compare this primary raw RAM interface against AtariARI-style named RAM fields~\citep{anand2019atariari}, RGB-derived OCAtari Vision object vectors~\citep{delfosse2024ocatari}, and stacked pixel inputs.
The interfaces expose different levels of structure. Raw RAM provides address-indexed bytes. 
AtariARI attaches semantic names to selected bytes, and OCAtari Vision exposes object positions and other attributes inferred from rendered frames.

The shared raw RAM policy processes $h_0 = o_t$ through two hidden layers with game-conditioned FiLM modulation. 
For game $k$ at layer $\ell \in \{1, 2\}$, a shared linear transform is shifted by a task-specific bias $b_{\ell,k}$ and scaled by an elementwise gain $g_{\ell,k}$:
\begin{equation}
\label{eq:atari-net}
h_{\ell} = \operatorname{ReLU}\!\left(
  (W_\ell h_{\ell-1} + c_\ell + b_{\ell,k}) \odot g_{\ell,k}\right), h_0 = o_t.
\end{equation}
A shared linear head maps $h_2$ to logits over the joystick actions, from which the evaluator samples via softmax using seeded uniform draws. 
Including an unused value head retained for checkpoint compatibility, the raw RAM network contains about $190$k parameters. 
For pixel-input comparisons, we use a three-layer CNN with a $512$-unit dense layer (about $1.7$M parameters) conditioned on game identity and four stacked $84\times84$ grayscale frames.

\subsection{CW10 Observation Structure and Policy}
\label{sec:inst-cw10}

The Continual World suite (CW10) consists of ten Meta-World robotic manipulation tasks~\citep{wolczyk2021continual}. 
Our observation wrapper extracts a coordinate vector (in meters) encoding the end-effector position, up to two task-relevant objects or sites, and the target goal, zero-padding unused slots. 
These coordinates let the policy represent relations such as the displacement from the gripper to an object or from an object to its target. 
The shared actor adopts the standard SAC architecture~\citep{haarnoja2018soft}: two $256$-unit ReLU layers feeding four Gaussian means $\mu(o_t)$ and four log standard deviations, with a single shared action head and no task identifier. 
At evaluation, the deterministic action $\tanh(\mu(o_t))$ commands 3-D end-effector displacement and gripper actuation.

\section{Method}
\label{sec:method}
\label{sec:algorithm}

AstraForge enables a compact shared neural policy to acquire and refine multi-task control behaviors without gradient updates through two complementary stages (Figure~\hyperref[fig:astra-v2-overview]{1}): \emph{Specification-Driven Weight Construction (SWC)} and \emph{Behavior-Guided Iterative Weight Repair (BWR)}.
Throughout both stages, an LLM weight editor (\texttt{gpt-6.2-astra}) operates inside a restricted CPU NumPy sandbox to read and write policy tensors, while an external controller owns all environment interaction, diagnostic recording, and candidate gating.
Algorithm~\hyperref[alg:astraforge]{1} summarizes the complete procedure.
The controller compares checkpoints by their mean task score on the selection resets, denoted by $S(\theta;\mathcal{E}_{\mathrm{sel}})$. Section~\hyperref[sec:exp-protocol]{5.1} defines the scores for each benchmark.

\subsection{Specification-Driven Weight Construction (SWC)}
\label{sec:swc}

In the construction stage, all policy tensors begin at zero ($\theta_{\mathrm{init}} \leftarrow \mathbf{0}$). 
The editor receives a structured specification bundle $\mathcal{C}$ containing the network architecture, observation and action conventions, natural-language descriptions of all $K$ tasks, and relevant excerpts of environment wrapper code. 
On Atari10, $\mathcal{C}$ includes a manifest mapping each input slot to its corresponding game block and ALE RAM address.
On CW10, $\mathcal{C}$ specifies the semantic meaning of each 3-D coordinate slot, e.g., enabling the editor to compute relative displacement toward a goal by assigning opposite-signed weights to end-effector and target coordinates.

Using only $\mathcal{C}$, the editor writes named \texttt{float32} parameter arrays inside the NumPy sandbox, validates tensor shapes and numerical finiteness, and submits an initial joint checkpoint $\theta^*_0$. 
Crucially, SWC requires \emph{zero environment rollouts} and \emph{zero forward queries}. 
The controller then evaluates $\theta^*_0$ on the selection panel $\mathcal{E}_{\mathrm{sel}}$ to establish the baseline suite score $S^*_0 = S(\theta^*_0; \mathcal{E}_{\mathrm{sel}})$.

\subsection{Behavior-Guided Iterative Weight Repair (BWR)}
\label{sec:bwr}

While SWC produces an executable initial policy, specification-derived weights inevitably contain inaccuracies in scaling, thresholds, or cross-task feature routing.
BWR addresses these failures over $R$ closed-loop repair rounds indexed by $\rho$ without computing gradients.

\begin{algorithm}[t]
\caption{AstraForge}
\label{alg:astraforge}
\begin{algorithmic}[1]
\REQUIRE Task suite $\{T_1,\ldots,T_K\}$, specification bundle $\mathcal{C}$, selection panel $\mathcal{E}_{\mathrm{sel}}$, rounds $R$, and forward budget $B_{\mathrm{fwd}}$.
\STATE Initialize shared policy tensors $\theta_{\mathrm{init}} \leftarrow \mathbf{0}$.
\STATE $\theta^*_0 \leftarrow \textsc{EditorConstruct}(\theta_{\mathrm{init}}, \mathcal{C})$ \hfill $\triangleright$ SWC: 0 rollouts, 0 probes
\STATE Evaluate $S^*_0 \leftarrow S(\theta^*_0; \mathcal{E}_{\mathrm{sel}})$ via Eq.~\eqref{eq:suite-score}.
\FOR{$\rho = 1$ {\bfseries to} $R$}
  \STATE Record one diagnostic episode $\tau_{\rho,k}$ per task $k \in \{1,\ldots,K\}$ under frozen parent $\theta^*_{\rho-1}$.
  \STATE Assemble visual piews, clip tool, observation bank, and run history $\mathcal{H}_{\rho-1}$.
  \STATE $\tilde\theta_\rho \leftarrow \textsc{EditorRepair}(\theta^*_{\rho-1}, \{\tau_{\rho,k}\}, \mathcal{H}_{\rho-1}, B_{\mathrm{fwd}})$ \hfill $\triangleright$ BWR: gradient-free edit
  \STATE Evaluate $S_\rho \leftarrow S(\tilde\theta_\rho; \mathcal{E}_{\mathrm{sel}})$ via Eq.~\eqref{eq:suite-score}.
  \STATE Update $(\theta^*_\rho, S^*_\rho)$ via strict-improvement gating in Eq.~\eqref{eq:gating}.
\ENDFOR
\STATE {\bfseries Return} autonomously deployable frozen policy $\theta^*_R$.
\end{algorithmic}
\end{algorithm}

\paragraph{Diagnostic rollout inspection.}
At the beginning of repair round $\rho$, the controller freezes the current retained parent $\theta^*_{\rho-1}$ and executes one diagnostic episode $\tau_{\rho,k}$ per task.
Rather than feeding raw high-frequency trajectories into context, the controller provides compact per-task summaries and evenly sampled visual piews, together with an on-demand clip inspection tool.
When the editor identifies a suboptimal behavior, such as mistimed firing in Space Invaders or missed grasping in CW10, it retrieves a short clip around the failure window to inspect exact observations, chosen actions, and rewards.

\paragraph{Fixed-observation forward queries.}
To verify how a tentative weight edit alters policy outputs before committing a submission, the editor is granted a fixed per-round budget $B_{\mathrm{fwd}}$ of batched forward queries over a static observation bank. 
On Atari10, the bank pairs observations from random-action trajectories with states sampled along the parent's own diagnostic rollouts, where each query returns the RAM values by address alongside the resulting action logits and softmax probabilities. 
On CW10, queries probe fixed initial observations and return both raw Gaussian means and $\tanh$-squashed actions. Because all probes operate on pre-recorded observations, forward queries incur zero additional environment steps.

\paragraph{Strict-improvement gating and adaptive targeting.}
At the end of round $\rho$, the editor either retains the parent or submits a single joint candidate $\tilde{\theta}_\rho$.
The controller evaluates $\tilde{\theta}_\rho$ across all $K$ tasks on $\mathcal{E}_{\mathrm{sel}}$ and updates the retained policy via strict-improvement gating:
\begin{equation}
\label{eq:gating}
\theta^*_\rho =
\begin{cases}
\tilde{\theta}_\rho & \text{if } S(\tilde{\theta}_\rho; \mathcal{E}_{\mathrm{sel}}) > S(\theta^*_{\rho-1}; \mathcal{E}_{\mathrm{sel}}),\\
\theta^*_{\rho-1} & \text{otherwise}.
\end{cases}
\end{equation}
Subsequent rounds receive the retained weights, construction notes, and the current run's history $\mathcal{H}_{\rho-1}$ of proposals and gating outcomes.
On Atari10, the controller also reports per-game selection scores: repair begins jointly across all games, and after a rejected proposal the controller focuses attention on the lowest-scoring game below $80\%$ capped HNS. 
When encountering repeated rejections, we propose rotating targets. 
Acceptance always remains governed by the unweighted suite mean in Eq.~\eqref{eq:gating}, and deployment executes the final retained network $\theta^*_R$ standalone without the LLM.

\section{Experiments}
\label{sec:results}

\begin{figure*}[t]
\centering
\includegraphics[width=\textwidth]{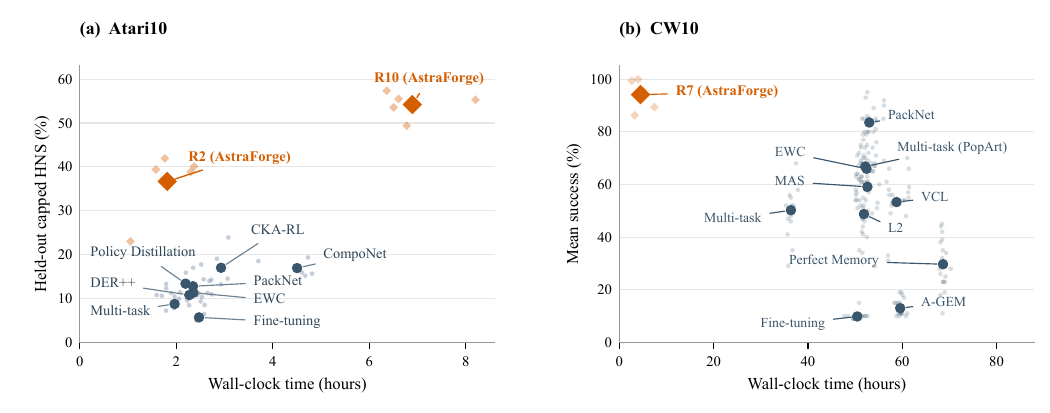}
\par\smallskip
{\small
\begin{tabular}{@{}lrrrr@{}}
\toprule
Raw RAM & Controller hours & Env.\ steps & Input tokens & Output tokens \\
\midrule
Through R2 & $1.81\pm0.55$ & 293,473 & 9.43M & 87.7k \\
Through R10 & $6.89\pm0.75$ & 1,327,834 & 46.47M & 293.1k \\
\bottomrule
\end{tabular}\par}
\caption{Baseline performance and recorded time. \textbf{(a)} Atari10 raw RAM capped HNS versus recorded time. Diamonds mark AstraForge checkpoints and circles mark 10M-step PPO endpoints. Small symbols show individual runs and large symbols show 5 run means. Controller hours include retries and show $\pm$ sample SD. Token counts are lower bounds. \textbf{(b)} CW10 success versus time. AstraForge uses five fresh-panel R7 results.}
\label{fig:runtime-main}
\end{figure*}

% JF-07: place the baseline and timing comparison before the repair curves.
\begin{figure*}[!t]
\centering
\includegraphics[width=\textwidth]{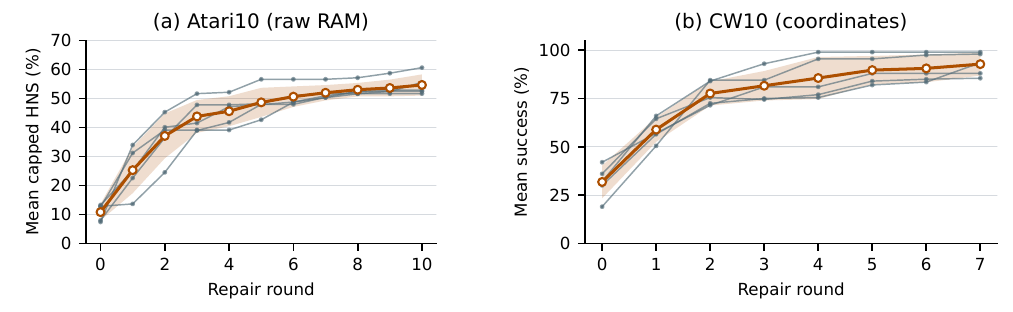}
\caption{Multi-task suite scores across repair rounds. \textbf{(a)} Atari10 shows retained raw RAM policies through round~10 on 5 selection reset seeds per game. \textbf{(b)} CW10 shows submitted coordinate-based policies through round~7 on 20 trajectory reset seeds per task. Round~0 denotes zero-rollout construction (SWC). Thin curves trace individual runs, and bold curves and shaded bands denote the mean and $\pm 1$ sample standard deviation (clipped to $[0, 100]\%$ on CW10).}
\label{fig:astra-learning-curves}
\end{figure*}

\subsection{Environmental Settings and Evaluation Metrics}
\label{sec:exp-protocol}

% JF-04: evaluation details moved here from Preliminaries.
The controller evaluates candidates on fixed selection resets $\mathcal{E}_{\mathrm{sel}}$. We use separate held-out resets $\mathcal{E}_{\mathrm{test}}$ for the main comparisons of frozen policies. For either reset panel $\mathcal{E}$, let $\hat{S}_k(\theta;\mathcal{E})$ denote the score of the frozen policy $\pi_\theta$ on task $T_k$. Then, the report the unweighted mean over the $K$ tasks is
\begin{equation}
\label{eq:suite-score}
S(\theta; \mathcal{E}) = \frac{1}{K}\sum_{k=1}^K \hat{S}_k(\theta; \mathcal{E}).
\end{equation}

\paragraph{Atari10 evaluation.}
We follow five independent raw RAM constructions through ten repair rounds. The controller selects checkpoints on five fixed reset seeds per game. We score the initial, early (R2), and final retained (R10) policies on the same 16 held-out reset seeds per game using matched action-sampling draws.
Policies act once every four emulator frames and receive native, unclipped rewards for up to $3{,}000$ decisions per episode. 
For each game $g$, we average raw episode returns across resets to obtain $\bar{R}_g$ and normalize against the random ($R_g^{\mathrm{rand}}$) and human ($R_g^{\mathrm{human}}$) reference scores of \citet{mnih2015human}. 
Capping each game's normalized contribution at $100\%$ yields the suite's capped human-normalized score (HNS):

\begin{equation}
\label{eq:hns}
\mathrm{HNS} = \frac{100}{K}\sum_{g=1}^K
  \min\!\left(1,\frac{\bar{R}_g - R_g^{\mathrm{rand}}}
                     {R_g^{\mathrm{human}} - R_g^{\mathrm{rand}}}\right).
\end{equation}

Each game contributes at most $10$ percentage points (pp) to the ten-game mean, while below-random returns retain their negative contribution.

\paragraph{CW10 evaluation.}
An episode succeeds if it satisfies the task's goal at least once within 200 environment steps. The suite score averages the ten per-task success rates. We track five shared-head actors through seven repair rounds on a common trajectory panel. Some historical endpoint resets had been used during development, so we evaluate the frozen actors again on 16 fresh reset seeds per task.

\subsection{Baselines}
\label{sec:baselines}

\paragraph{Atari10 baselines.}
We train eight PPO references~\citep{schulman2017proximal} on the same raw RAM inputs as AstraForge. 
Seven methods train sequentially for $1$M decisions per game in the order listed in Section~\hyperref[sec:inst-atari]{3.2}.
They are Fine-tuning, EWC~\citep{kirkpatrick2017overcoming}, PackNet~\citep{mallya2018packnet}, CompoNet~\citep{malagon2024selfcomp}, CKA-RL~\citep{Hu2025}, a DER++-style PPO adaptation~\citep{buzzega2020dark}, and Policy Distillation~\citep{rusu2016policydistillation}.
Multi-task PPO samples all ten games in parallel for $10$M decisions total and uses the same game-conditioned MLP and shared heads as AstraForge. 
For all methods, we use the same holdout resets, seeded stochastic action sampling, episode cap and capped HNS calculation.

\paragraph{CW10 baselines.}
We use the CW10 SAC results reported by \citet{wolczyk2021continual}. The continual baselines are Fine-tuning, L2, EWC~\citep{kirkpatrick2017overcoming}, MAS~\citep{aljundi2018mas}, VCL~\citep{nguyen2018vcl}, PackNet~\citep{mallya2018packnet}, A-GEM~\citep{chaudhry2019agem}, and Perfect Memory.
The two joint-training baselines are Multi-task SAC and its PopArt variant~\citep{hessel2019popart}.
These agents use task-specific action heads and stochastic evaluation. 
AstraForge shares one deterministic head across tasks.

\begin{table}[!t]
\centering
\caption{Atari10 capped HNS (\%) with the same raw RAM inputs and 16 held-out reset seeds per game. Values are mean $\pm$ sample SD over 5 runs per method. Each PPO run uses $10$M training decisions.}
\label{tab:atari10-raw-ram}
%\small
\setlength{\tabcolsep}{4pt}
\begin{tabular}{@{}lr@{}}
\toprule
Method & Capped HNS (\%) $\uparrow$ \\
\midrule
\multicolumn{2}{@{}l}{\textit{AstraForge (raw RAM)}} \\
R0 (construction) & $12.08\pm2.66$ \\
R2 (2 repairs) & $36.68\pm7.72$ \\
\textbf{R10 (10 repairs)} & $\mathbf{54.22\pm3.03}$ \\
\midrule
\multicolumn{2}{@{}l}{\textit{Raw RAM PPO (10M decisions)}} \\
CKA-RL & $17.01\pm4.48$ \\
CompoNet & $16.93\pm1.87$ \\
Policy Distillation & $13.39\pm3.21$ \\
PackNet & $12.79\pm3.29$ \\
EWC & $11.32\pm1.88$ \\
DER++-style PPO & $10.79\pm0.44$ \\
Multi-task PPO & $8.76\pm1.42$ \\
Fine-tuning & $5.70\pm0.55$ \\
\bottomrule
\end{tabular}
\end{table}

\subsection{Main Experimental Results}
\label{sec:main-results}

Figure~\hyperref[fig:runtime-main]{2} compares performance and recorded runtime for AstraForge and the RL baselines on both suites.

\paragraph{Environment interactions and wall-clock efficiency.}
On Atari10, AstraForge uses an average of $0.29$M environment decisions through R2 selection and $1.33$M through R10, and checkpoint scoring accounts for most of those decisions.
The mean recorded controller time is $1.81$ hours through R2 and $6.89$ hours through R10.
The eight raw RAM PPO methods take $1.97$--$4.50$ hours on average, including scheduled evaluations (Figure~\hyperref[fig:runtime-main]{2}a).
On CW10, the R7 policies achieve higher mean success in less recorded time than the SAC checkpoints at 10M steps on the original hardware (Figure~\hyperref[fig:runtime-main]{2}b).
\subsection{Repair Dynamics and Cross-Task Interference}
\label{sec:dynamics}

\paragraph{Repair gains on Atari10.}
On held-out resets, every repaired raw RAM policy scores higher than its own construction. Much of the gain is already visible at the early checkpoint, and each run improves further by its final checkpoint. Figure~\hyperref[fig:astra-learning-curves]{3}a shows the repair curves on selection resets.

With the same raw RAM inputs, AstraForge reaches $36.68\%$ capped HNS at R2 and $54.22\%$ at R10. The highest $10$M-step PPO mean is $17.01\%$ for CKA-RL, giving gaps of $19.67$ and $37.21$ percentage points at R2 and R10. Multi-task PPO reaches $8.76\%$ with the same architecture and access to all ten games during training (Table~\hyperref[tab:atari10-raw-ram]{1}).

\paragraph{Shared-head manipulation on CW10.}
As shown in Figure~\hyperref[fig:astra-learning-curves]{3}b, submitted actors improve most rapidly in the early rounds.
The frozen actors achieve similar mean success on fresh and historical resets.
Their fresh-panel mean also exceeds the published task-headed SAC results (Table~\hyperref[tab:cw10-sac]{2}).

\begin{table}[!t]
\centering
\caption{CW10 success rate (\%). AstraForge deploys a single shared action head across 5 frozen runs on independent resets. Published 10M-step SAC references use task-specific heads. The brackets show $90\%$ confidence intervals \citep{wolczyk2021continual}.}
\label{tab:cw10-sac}
\small
\begin{tabular}{@{}lr@{}}
\toprule
Method & Success (\%) $\uparrow$ \\
\midrule
\textbf{AstraForge (single head, 5 runs)} & $\mathbf{94.13\pm6.10}$ \\
\midrule
\multicolumn{2}{@{}l}{\textit{Published SAC references: context only (10M steps)}} \\
PackNet & $83\ [81,85]$ \\
EWC & $66\ [62,69]$ \\
Multi-task (PopArt) & $65\ [63,67]$ \\
MAS & $59\ [56,61]$ \\
VCL & $53\ [49,58]$ \\
Multi-task & $51\ [48,53]$ \\
L2 & $48\ [43,53]$ \\
Perfect Memory & $29\ [26,31]$ \\
A-GEM & $13\ [12,14]$ \\
Fine-tuning & $10\ [10,11]$ \\
\bottomrule
\end{tabular}
\end{table}

\paragraph{Per-task gains from repair.}
On independent Atari10 resets, repair raises the mean score of every game. Asterix and Q*bert gain the most, Breakout reaches the score cap in every run, and Seaquest and Ms.\ Pac-Man retain the lowest scores. On the historical CW10 panel, most tasks are solved consistently.
On \texttt{peg-unplug-side}, each frozen actor either succeeds on every reset or fails on every reset.

\paragraph{Early-round concentration and suite-level trade-offs.}
The early rounds account for most of the suite gain on both trajectory panels. Later edits show what the suite-level gate permits.
Between R3 and R4 on Atari10, Kung-Fu Master improves while Space Invaders declines and the suite mean rises. On CW10, one actor first solves \texttt{peg-unplug-side} in its final round, while another keeps an earlier checkpoint.

\subsection{Ablation Study}
\label{sec:ablations}
\label{sec:diagnostics}

\begin{figure*}[!t]
\centering
\includegraphics[width=\textwidth]{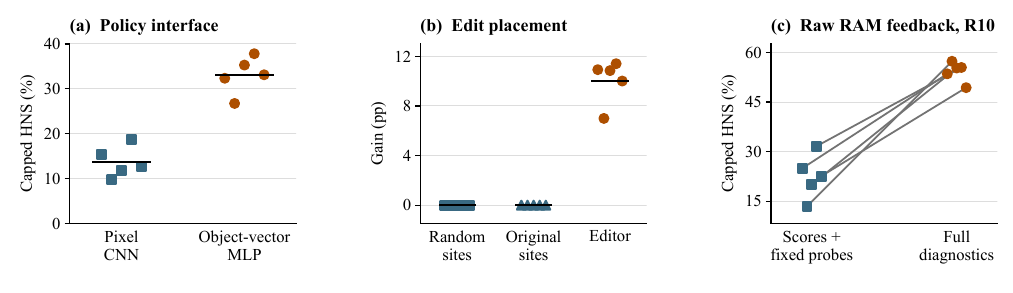}
\caption{Mechanistic Atari10 ablations with five constructions per condition. \textbf{(a)} OCAtari Vision MLP and Pixel CNN at R2 on shared fresh resets ($33.07\pm4.12\%$ and $13.70\pm3.49\%$ capped HNS). \textbf{(b)} Shuffling the editor's signed increments over random or original coordinates yields zero accepted OCAtari Vision edits through R2. The editor gains $10.03\pm1.77$ pp. \textbf{(c)} Raw RAM R10 capped HNS on 16 held-out reset seeds per game. The lines connect runs from the same R0 weights.
%Scores with fixed probes average $22.51\pm6.66\%$ and full diagnostics average $54.22\pm3.03\%$. The mean paired difference is $+31.71$ pp ($95\%$ paired $t$-interval $[21.76,41.67]$ pp).
}
\label{fig:atari-ablations}
\end{figure*}

\begin{table*}[!t]
\centering
\caption{Atari10 capped HNS across five runs per interface. Selection scores use 5 reset seeds per game. The gain is measured from each run's own construction, in percentage points. The held-out column evaluates the checkpoint retained after R10 on 16 random seeds.}
\label{tab:interface-ablation}
\small
\setlength{\tabcolsep}{3.5pt}
\begin{tabular}{@{}lrrrrr@{}}
\toprule
 & \multicolumn{4}{c}{Selection resets} & Held-out resets \\
\cmidrule(lr){2-5}\cmidrule(l){6-6}
Interface & R0 (\%) & R2 (\%) & R10 (\%) & R0 to R10 (pp) & R10 (\%) \\
\midrule
Raw RAM & $10.78\pm2.86$ & $\mathbf{37.09\pm7.74}$ & $\mathbf{54.67\pm3.66}$ & $\mathbf{+43.88\pm5.48}$ & $\mathbf{54.22\pm3.03}$ \\
OCAtari Vision & $\mathbf{21.47\pm4.44}$ & $34.76\pm2.23$ & $43.98\pm4.37$ & $+22.51\pm7.59$ & $42.51\pm3.01$ \\
AtariARI (named) & $16.19\pm1.65$ & $28.58\pm5.18$ & $39.82\pm5.54$ & $+23.63\pm5.31$ & $38.88\pm5.75$ \\
\bottomrule
\end{tabular}
\end{table*}

\begin{figure}[!t]
\centering
\includegraphics[width=\columnwidth]{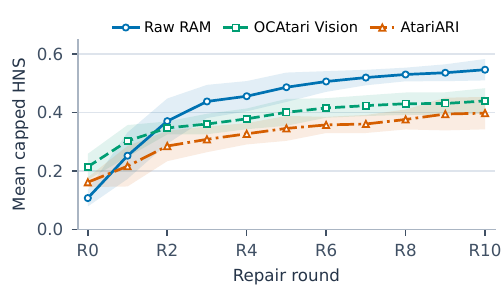}
\caption{Observation interface ablation. Atari10 capped HNS for retained policies on five selection reset seeds per game.  Lines show the mean across five runs per interface and shading shows $\pm$ one sample SD. R0 is each interface's own construction.}
\label{fig:atari-representation-gain}
\end{figure}

\paragraph{Performance gain analysis on structure information.}
We compare raw RAM with AtariARI-style named RAM fields~\citep{anand2019atariari} and RGB-derived OCAtari Vision objects~\citep{delfosse2024ocatari}. The RAM interfaces share an input layout and parameter count. OCAtari Vision uses a wider vector.
Figure~\hyperref[fig:atari-ablations]{4} compares the policy interfaces at R2 and summarizes the two repair ablations.

OCAtari Vision gives the strongest initial policy, followed by AtariARI and raw RAM (Table~\hyperref[tab:interface-ablation]{3}). By R2 the raw RAM mean leads both, and the gap widens over subsequent repairs (Figure~\hyperref[fig:atari-representation-gain]{5}). Raw RAM gains the most from construction and also leads on held-out resets at R10. The suite average hides differences across games. Raw RAM gains especially strongly on Asterix, AtariARI finishes highest on Q*bert and Enduro, and OCAtari Vision leads on Pong, Seaquest and Ms.\ Pac-Man.

With the AtariARI inputs and network fixed, giving the editor semantic field names improves held-out construction scores in every run pair.

In the separate R2 comparison on fresh resets, every object-vector policy outscores every pixel policy.
The object-vector mean is higher on each game (Figure~\hyperref[fig:atari-ablations]{4}a). This comparison changes both the input and the network architecture.

\paragraph{Ablation on shuffled weight-edit controls.}
On OCAtari Vision, we keep the signed increments within each tensor and randomize either locations or assignment among the editor's chosen locations.
Figure~\hyperref[fig:atari-ablations]{4}b shows that both controls keep their initial policy throughout, while the editor improves every construction.
%Which increment goes to which weight matters even when the set of edited weights is fixed.

\begin{samepage}
\paragraph{Behavioral-diagnostics ablation.}
Each Raw RAM construction starts two repair runs. Both editors receive scores and fixed probes. One also sees trajectory summaries, previews, clips and rollout probes. The full-diagnostics runs score higher in every held-out pair at R2 and R10, with a larger mean gap at R10 \mbox{(Figure~\hyperref[fig:atari-ablations]{4}c)}.
\par
\end{samepage}

\FloatBarrier
\begin{samepage}
\subsection{Parameter and Edit-Budget Sensitivity Analysis}
\label{sec:sensitivity}

Atari10 raw RAM proposals typically edit few weights, as do the final accepted CW10 edits.
Each CW10 budget uses one repair trajectory from the same construction.
The tightest scalar-edit cap matches the uncapped endpoint, success varies nonmonotonically with the cap, and both forward-query budgets finish near ceiling (Table~\hyperref[tab:cw10-budget-ablation]{4}).
\par
\end{samepage}

\begin{table}[!htb]
\centering\small
\caption{CW10 sensitivity to per-round scalar-edit caps and forward-query budgets on the historical evaluation panel (160 episodes per condition), starting from CW10 construction~3.}
\label{tab:cw10-budget-ablation}
\begin{tabular}{@{}llr@{}}
\toprule
Budget varied & Limit per round & Successes \\
\midrule
Scalar edits & 32 & 159/160 \\
 & 256 & 160/160 \\
 & 1,024 & 145/160 \\
 & Uncapped & 159/160 \\
\midrule
Forward calls & 10 & 159/160 \\
 & Unlimited & 160/160 \\
\bottomrule
\end{tabular}
\end{table}

\FloatBarrier

\section{Discussion}
\label{sec:limitations}

\paragraph{Observation structure during construction and repair.}
Semantic field names help the editor construct policies from the same AtariARI inputs. The repair comparison captures the combined effects of complete observation interfaces, including which bytes or object features each policy can access.

\paragraph{Placement of sparse edits.}
The OCAtari Vision shuffle controls preserve the signed increments in each tensor. 
As shown in Figure~\hyperref[fig:atari-ablations]{4}b, even when a shuffle also preserves the edited locations, it loses the benefit of the original proposal. 
This localizes the effect to the assignment of increments within the tensor. 
%The controls leave open how the editor chose that assignment.

\paragraph{Suite-level gating and cross-task interference.}
The gate protects the retained mean on the selection panel (Eq.~\hyperref[eq:gating]{2}). Individual tasks can still regress. Because repair revisits the entire suite, these trajectories measure interference among jointly accessible tasks.

\paragraph{Interpreting RL baseline comparisons.}
The paired Atari10 checkpoints measure repair gains within the same policy. The raw RAM comparison matches observations and held-out evaluation across all eight PPO methods. Multi-task PPO also shares AstraForge's architecture and joint access to all ten games. The seven sequential methods retain their own task schedules and parameter-sharing rules. On CW10, the published SAC references use task-specific heads and stochastic actions.

\section{Conclusion and Limitations}
\label{sec:conclusion}

AstraForge constructs a shared policy from task specifications and repairs its weights using recorded behavior. The frozen network acts on its own. Every Atari10 raw RAM run improves on held-out resets, and a shared CW10 actor achieves high success across manipulation tasks. The observation ablation shows why both construction and repair should be evaluated when choosing an input representation.

%\paragraph{Limitations.}
%We evaluate new resets of familiar tasks. Transfer to new tasks and retention after access to earlier environments ends remain open. Direct weight construction on pixels also trails the object-vector policy, and the CW10 budget sweeps cover a single starting construction. Hosted-model changes, incomplete session logs and unobserved provider-side compute limit estimates of total editor cost.

\bibliography{refs}

@misc{takehi2026sparks,
  title={Sparks of Weight-Space Programming: {LLMs} Can Natively Read and Write Neural Network Weights},
  author={Takehi, Rikiya and Teoh, Jayden and Zhang, Alex and Khattab, Omar},
  year={2026},
  howpublished={MIT CSAIL research blog},
  month=nov,
  url={https://rikiyat.github.io/blog/weight-space-programming/},
  note={Accessed December 6, 2026}
}

@article{gross2026weight,
  title={Weight-Space Programming of Policies and Their Verification via Model Checking},
  author={Gross, Dennis},
  journal={arXiv preprint arXiv:2611.11604},
  year={2026},
  url={https://arxiv.org/abs/2611.11604}
}

@article{kirkpatrick2017overcoming,
  title={Overcoming catastrophic forgetting in neural networks},
  author={Kirkpatrick, James and Pascanu, Razvan and Rabinowitz, Neil and Veness, Joel and Desjardins, Guillaume and Rusu, Andrei A. and Milan, Kieran and Quan, John and Ramalho, Tiago and Grabska-Barwinska, Agnieszka and others},
  journal={Proceedings of the National Academy of Sciences},
  volume={114},
  number={13},
  pages={3521--3526},
  year={2017},
  url={https://arxiv.org/abs/1612.00796}
}

@inproceedings{buzzega2020dark,
  title={Dark Experience for General Continual Learning: a Strong, Simple Baseline},
  author={Buzzega, Pietro and Boschini, Matteo and Porrello, Angelo and Abati, Davide and Calderara, Simone},
  booktitle={Advances in Neural Information Processing Systems},
  volume={33},
  year={2020},
  url={https://arxiv.org/abs/2004.07211}
}

@inproceedings{mallya2018packnet,
  title={PackNet: Adding Multiple Tasks to a Single Network by Iterative Pruning},
  author={Mallya, Arun and Lazebnik, Svetlana},
  booktitle={Proceedings of the IEEE Conference on Computer Vision and Pattern Recognition},
  year={2018},
  url={https://arxiv.org/abs/1711.05769}
}

@article{wolczyk2021continual,
  title={Continual World: A Robotic Benchmark For Continual Reinforcement Learning},
  author={Wo{\l}czyk, Maciej and Zaj{\k{a}}c, Micha{\l} and Pascanu, Razvan and Kuci{\'n}ski, {\L}ukasz and Mi{\l}o{\'s}, Piotr},
  journal={Advances in Neural Information Processing Systems},
  volume={34},
  year={2021},
  url={https://arxiv.org/abs/2105.10919}
}

@inproceedings{yu2020metaworld,
  title={{Meta-World}: A Benchmark and Evaluation for Multi-Task and Meta Reinforcement Learning},
  author={Yu, Tianhe and Quillen, Deirdre and He, Zhanpeng and Julian, Ryan and Hausman, Karol and Finn, Chelsea and Levine, Sergey},
  booktitle={Proceedings of the Conference on Robot Learning},
  series={Proceedings of Machine Learning Research},
  volume={100},
  pages={1094--1100},
  year={2020},
  url={https://proceedings.mlr.press/v100/yu20a.html}
}

@article{dohare2024loss,
  title={Loss of plasticity in deep continual learning},
  author={Dohare, Shibhansh and Hernandez-Garcia, J. Fernando and Lan, Qingfeng and Rahman, Parash and Mahmood, A. Rupam and Sutton, Richard S.},
  journal={Nature},
  volume={632},
  pages={768--774},
  year={2024},
  url={https://arxiv.org/abs/2306.13812}
}

@article{khetarpal2022towards,
  title={Towards Continual Reinforcement Learning: A Review and Perspectives},
  author={Khetarpal, Khimya and Riemer, Matthew and Rish, Irina and Precup, Doina},
  journal={Journal of Artificial Intelligence Research},
  volume={75},
  pages={1401--1476},
  year={2022},
  url={https://arxiv.org/abs/2012.13490}
}

@article{machado2018revisiting,
  title={Revisiting the Arcade Learning Environment: Evaluation Protocols and Open Problems for General Agents},
  author={Machado, Marlos C. and Bellemare, Marc G. and Talvitie, Erik and Veness, Joel and Hausknecht, Matthew and Bowling, Michael},
  journal={Journal of Artificial Intelligence Research},
  volume={61},
  pages={523--562},
  year={2018},
  url={https://arxiv.org/abs/1709.06009}
}

@article{schulman2017proximal,
  title={Proximal Policy Optimization Algorithms},
  author={Schulman, John and Wolski, Filip and Dhariwal, Prafulla and Radford, Alec and Klimov, Oleg},
  journal={arXiv preprint arXiv:1707.06347},
  year={2017},
  url={https://arxiv.org/abs/1707.06347}
}

@inproceedings{ma2023eureka,
  title={Eureka: Human-Level Reward Design via Coding Large Language Models},
  author={Ma, Yecheng Jason and Liang, William and Wang, Guanzhi and Huang, De-An and Bastani, Osbert and Jayaraman, Dinesh and Zhu, Yuke and Fan, Linxi and Anandkumar, Anima},
  booktitle={International Conference on Learning Representations},
  year={2024},
  url={https://arxiv.org/abs/2310.12931}
}

@article{hu2024automated,
  title={Automated Design of Agentic Systems},
  author={Hu, Shengran and Lu, Cong and Clune, Jeff},
  journal={arXiv preprint arXiv:2408.08435},
  year={2024},
  url={https://arxiv.org/abs/2408.08435}
}

@article{jiang2025aide,
  title={AIDE: AI-Driven Exploration in the Space of Code},
  author={Jiang, Zhengyao and others},
  journal={arXiv preprint arXiv:2502.13138},
  year={2025},
  url={https://arxiv.org/abs/2502.13138}
}

@inproceedings{yang2024large,
  title={Large Language Models as Optimizers},
  author={Yang, Chengrun and Wang, Xuezhi and Lu, Yifeng and Liu, Hanxiao and Le, Quoc V. and Zhou, Denny and Chen, Xinyun},
  booktitle={International Conference on Learning Representations},
  year={2024},
  url={https://arxiv.org/abs/2309.03409}
}

@inproceedings{madaan2023self,
  title={Self-Refine: Iterative Refinement with Self-Feedback},
  author={Madaan, Aman and Tandon, Niket and Gupta, Prakhar and Hallinan, Skyler and Gao, Luyu and Wiegreffe, Sarah and Alon, Uri and Dziri, Nouha and Prabhumoye, Shrimai and Yang, Yiming and Gupta, Shashank and Majumder, Bodhisattwa Prasad and Hermann, Katherine and Welleck, Sean and Yazdanbakhsh, Amir and Clark, Peter},
  booktitle={Advances in Neural Information Processing Systems},
  volume={36},
  year={2023},
  url={https://arxiv.org/abs/2303.17651}
}

@inproceedings{ilharco2023editing,
  title={Editing Models with Task Arithmetic},
  author={Ilharco, Gabriel and Ribeiro, Marco Tulio and Wortsman, Mitchell and Gururangan, Suchin and Schmidt, Ludwig and Hajishirzi, Hannaneh and Farhadi, Ali},
  booktitle={International Conference on Learning Representations},
  year={2023},
  url={https://arxiv.org/abs/2212.04089}
}

@article{sun2025transformer,
  title={Transformer-Squared: Self-Adaptive LLMs},
  author={Sun, Qi and others},
  journal={arXiv preprint arXiv:2501.06252},
  year={2025},
  url={https://arxiv.org/abs/2501.06252}
}

@article{zweiger2025self,
  title={Self-Adapting Language Models},
  author={Zweiger, Adam and others},
  journal={arXiv preprint arXiv:2506.10943},
  year={2025},
  url={https://arxiv.org/abs/2506.10943}
}

@inproceedings{malagon2024selfcomp,
  title={Self-Composing Policies for Scalable Continual Reinforcement Learning},
  author={Malag{\'o}n, Mikel and Ceberio, Josu and Lozano, Jose A.},
  booktitle={Proceedings of the 41st International Conference on Machine Learning},
  volume={235},
  pages={34432--34460},
  year={2024},
  url={https://proceedings.mlr.press/v235/malagon24a.html}
}

@misc{Hu2025,
  doi = {10.48550/ARXIV.2510.19314},
  url = {https://arxiv.org/abs/2510.19314},
  author = {Hu, Jinwu and Lian, Zihao and Wen, Zhiquan and Li, Chenghao and Chen, Guohao and Wen, Xutao and Xiao, Bin and Tan, Mingkui},
  title = {Continual Knowledge Adaptation for Reinforcement Learning},
  publisher = {arXiv},
  year = {2025},
  copyright = {Creative Commons Attribution 4.0 International},
}

@inproceedings{rusu2016policydistillation,
  title = {Policy Distillation},
  author = {Rusu, Andrei A. and Colmenarejo, Sergio Gomez and Gulcehre, Caglar and
            Desjardins, Guillaume and Kirkpatrick, James and Pascanu, Razvan and
            Mnih, Volodymyr and Kavukcuoglu, Koray and Hadsell, Raia},
  booktitle = {International Conference on Learning Representations},
  year = {2016},
  url = {https://arxiv.org/abs/1511.06295}
}

@inproceedings{haarnoja2018soft,
  author={Haarnoja, Tuomas and Zhou, Aurick and Abbeel, Pieter and Levine, Sergey},
  title={Soft Actor-Critic: Off-Policy Maximum Entropy Deep Reinforcement Learning with a Stochastic Actor},
  booktitle={Proceedings of the 35th International Conference on Machine Learning},
  volume={80},
  pages={1861--1870},
  year={2018},
  url={https://proceedings.mlr.press/v80/haarnoja18b.html}
}

@article{mnih2015human,
  author={Mnih, Volodymyr and Kavukcuoglu, Koray and Silver, David and Rusu, Andrei A. and Veness, Joel and Bellemare, Marc G. and Graves, Alex and Riedmiller, Martin and Fidjeland, Andreas K. and Ostrovski, Georg and others},
  title={Human-level control through deep reinforcement learning},
  journal={Nature},
  volume={518},
  pages={529--533},
  year={2015},
  doi={10.1038/nature14236}
}

@inproceedings{yadav2023ties,
  title={TIES-Merging: Resolving Interference When Merging Models},
  author={Yadav, Prateek and Tam, Derek and Choshen, Leshem and Raffel, Colin and Bansal, Mohit},
  booktitle={Advances in Neural Information Processing Systems},
  year={2023},
  url={https://arxiv.org/abs/2306.01708}
}

@inproceedings{chaudhry2019agem,
  title={Efficient Lifelong Learning with {A-GEM}},
  author={Chaudhry, Arslan and Ranzato, Marc'Aurelio and Rohrbach, Marcus and Elhoseiny, Mohamed},
  booktitle={International Conference on Learning Representations},
  year={2019},
  url={https://arxiv.org/abs/1812.00420}
}

@inproceedings{hessel2019popart,
  title={Multi-Task Deep Reinforcement Learning with {PopArt}},
  author={Hessel, Matteo and Soyer, Hubert and Espeholt, Lasse and Czarnecki, Wojciech and Schmitt, Simon and van Hasselt, Hado},
  booktitle={Proceedings of the AAAI Conference on Artificial Intelligence},
  volume={33},
  number={1},
  pages={3796--3803},
  year={2019},
  doi={10.1609/aaai.v33i01.33013796},
  url={https://doi.org/10.1609/aaai.v33i01.33013796}
}

@inproceedings{nguyen2018vcl,
  title={Variational Continual Learning},
  author={Nguyen, Cuong V. and Li, Yingzhen and Bui, Thang D. and Turner, Richard E.},
  booktitle={International Conference on Learning Representations},
  year={2018},
  url={https://arxiv.org/abs/1710.10628}
}

@inproceedings{aljundi2018mas,
  title={Memory Aware Synapses: Learning What (not) to Forget},
  author={Aljundi, Rahaf and Babiloni, Francesca and Elhoseiny, Mohamed and Rohrbach, Marcus and Tuytelaars, Tinne},
  booktitle={European Conference on Computer Vision},
  year={2018},
  url={https://arxiv.org/abs/1711.09601}
}

@article{delfosse2024ocatari,
  title={{OCAtari}: {O}bject-Centric {Atari} 2600 Reinforcement Learning Environments},
  author={Delfosse, Quentin and Bl{\"u}ml, Jannis and Gregori, Bjarne and Sztwiertnia, Sebastian and Kersting, Kristian},
  journal={Reinforcement Learning Journal},
  volume={1},
  pages={400--449},
  year={2024}
}

@inproceedings{anand2019atariari,
  title={Unsupervised State Representation Learning in {Atari}},
  author={Anand, Ankesh and Racah, Evan and Ozair, Sherjil and Bengio, Yoshua and C{\^o}t{\'e}, Marc-Alexandre and Hjelm, R. Devon},
  booktitle={Advances in Neural Information Processing Systems},
  volume={32},
  year={2019},
  url={https://arxiv.org/abs/1906.08226}
}

@article{liang2022code,
  title={Code as Policies: Language Model Programs for Embodied Control},
  author={Liang, Jacky and Huang, Wenlong and Xia, Fei and Xu, Peng and Hausman, Karol and Ichter, Brian and Florence, Pete and Zeng, Andy},
  journal={arXiv preprint arXiv:2209.07753},
  year={2022},
  url={https://arxiv.org/abs/2209.07753}
}

@article{salimans2017evolution,
  title={Evolution Strategies as a Scalable Alternative to Reinforcement Learning},
  author={Salimans, Tim and Ho, Jonathan and Chen, Xi and Sidor, Szymon and Sutskever, Ilya},
  journal={arXiv preprint arXiv:1703.03864},
  year={2017},
  url={https://arxiv.org/abs/1703.03864}
}
\bibliographystyle{icml2026}

\end{document}